%% file: main.tex
\documentclass[11pt,a4paper]{article}
\input{identity}

\usepackage{caspian}
\begin{document}
\frontmatter
\begin{paperabstract}
We introduce \Model, a compact optical character recognition (OCR) system for CPUs and the first release in the Caspian family of open-weight models. The system returns a transcript in reading order together with a confidence score and a polygon for each word. A shared detector extracts text lines from the page. For each line, a router combines the visual evidence in the line with the distribution of scripts on the page to select among four recognizers. The default CPU configuration requires 12.39\,MB of model files at startup and 40.73\,MB when all four recognizers are present. Recognizing an entire line lets the model use context across words, but the decoder gives only approximate word boundaries. We recover an initial span from the alignment between decoded characters and image columns, then refine its edges using the distribution of ink in the line. We measure word recall on 581 held-out pages, requiring an exact transcription and an intersection over union of at least 0.75 between the predicted and reference polygons. With the network weights held fixed, boundary refinement increases recall from 20.70\% to 44.75\%. We compare seven OCR systems on four word localization tasks and three document content tasks. \Model{} ranks first with a mean score of 73.88 across the seven tasks (1,269 held-out units), a margin of 4.23 points over the next system. The paired 95\% bootstrap interval for this margin is 2.99--5.07 points when we reselect the strongest alternative in each sample. On the six public tasks (954 units), the mean score is 72.05 and the margin is 3.76 points. With 16 CPU workers, the system processes 18.50 pages per second on a mix of receipts and handwriting and 4.60 pages per second on denser documents.
\end{paperabstract}

\begin{figure}[!ht]
\centering
\includegraphics[width=\linewidth]{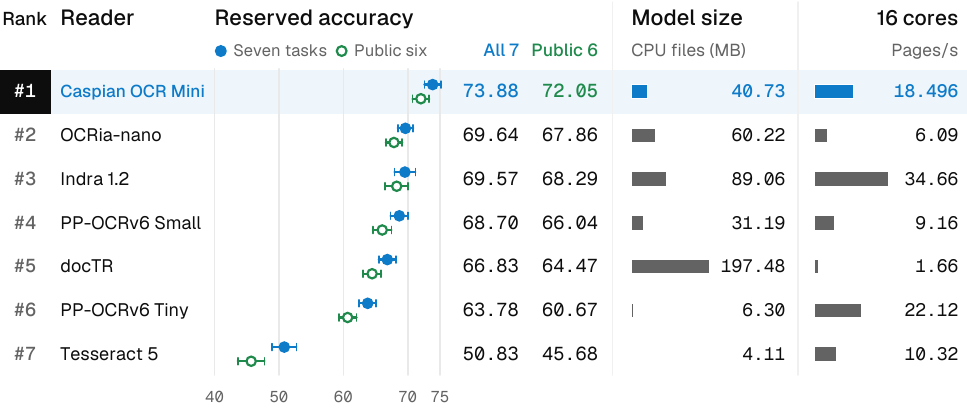}
\caption{Accuracy, model size and CPU throughput for seven OCR systems. We rank systems by the unweighted mean across seven tasks. The six-task mean excludes the private business documents. Horizontal bars show 95\% bootstrap intervals. File sizes include all recognizers in the balanced CPU configuration. We measure throughput on the same 32 pages with 16 CPU workers. Accuracy runs use CPUs except for docTR, which uses an H100.}
\label{fig:overview}
\end{figure}

\contentspage
\section{Introduction}
A receipt can list the same price on several lines. To match each price to an item, a document reader must distinguish the occurrences by position. Even a box that identifies the correct line may cover part of a neighboring field. This distinction is easy to miss when scoring OCR systems. For example, on the 100 receipts in CORD v2 \citep{cord}, \Model{} recovers 90.45\% of the words under the matching rule in Section~\ref{sec:protocol}. Requiring the polygon of each word to have an intersection over union (IoU) of at least 0.75 with the reference reduces recall to 75.34\%, without changing a single prediction.

One way to obtain word coordinates is to detect words individually and recognize each crop in isolation. This discards neighboring text that could resolve an ambiguous glyph. We instead recognize full lines and reconstruct the geometry of each word from the sequence of character predictions. In \Model{}, we retain the frame index of each decoded character and use the distribution of ink near the inferred boundaries to adjust each word polygon. This lets us evaluate the effect of alignment while keeping the detector and recognizers fixed.

A second constraint arises from the cost of handling multiple scripts on a CPU. A page of printed English rarely requires the 6,500 output classes of our Chinese, Japanese and Korean (CJK) recognizer. Yet a short string of digits gives little evidence for choosing one alphabet over another. We use a shared line detector and combine the script scores of each line with those of the other lines on the page. The reader loads additional recognizers on demand and can evaluate two alternatives when the first choice is uncertain.

We evaluate transcription, word geometry and reading order separately. On 184,676 reference words from the held-out partition, the revised alignment recovers 82,645 exact matches at an overlap threshold of 0.75, compared with 38,219 before refinement. The improvement has a measurable cost. In paired runs on 16 CPU cores, median throughput falls by 4.1\%. The change in throughput with page density is larger still, so we report both latency and throughput for two fixed workloads.

The \href{\sdkurl/tree/main}{Python software development kit (SDK) and evaluation code}, \href{\huburl/tree/main}{model files} and \href{\sdkurl/blob/main/BENCHMARKS.md}{benchmark tables} accompany this paper. Section~\ref{sec:release} describes the release, its license terms and the limits of reproducing the evaluation.

\section{Model Architecture}
Figure~\ref{fig:architecture} shows the inference path. Following compact OCR pipelines \citep{pp,doctr,ocria,indra}, we separate text detection from recognition. Unlike image-to-sequence models that decode a page as a sequence of tokens \citep{dsocr}, our recognizers operate independently on rectified lines. Page context affects the choice of recognizer. No external language model is required. The reader records the inverse of each geometric transformation so that it can project the final word polygons back to the original page, including when the input is rotated.
\fig{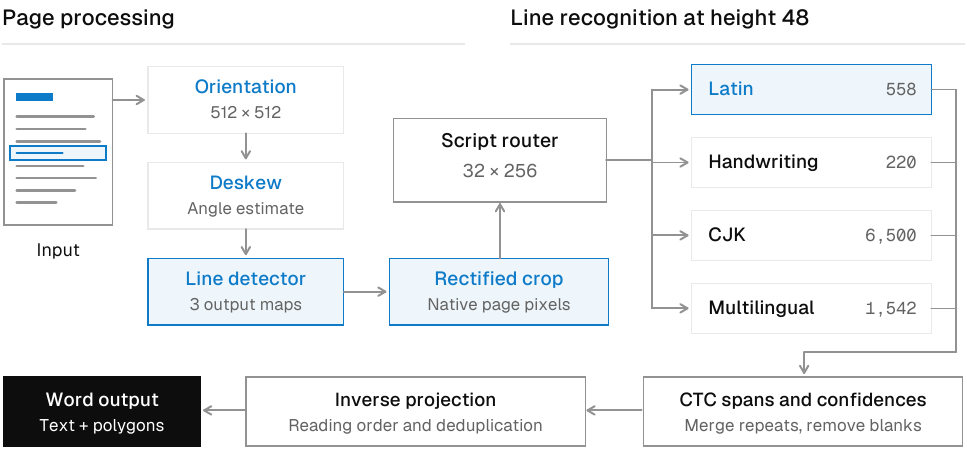}{Inference graph. Projection widths include the blank symbol for connectionist temporal classification (CTC). The CJK branch handles Chinese, Japanese and Korean. The Latin branch loads at startup. The other three load on demand. Ambiguous lines can use a second branch.}
\subsection{Inference Cost}
Let $D$ be the set of detector calls, $N$ the number of retained lines and $S_i$ the specialists evaluated on line $i$ of width $w_i$. We approximate inference work as
\begin{equation}\label{eq:work}
 C_{\rm page} \simeq C_{\rm orient}+\sum_{d\in D} C_{\rm det}(H_d,W_d)
 +C_{\rm route}(N)+\sum_{i=1}^{N}\sum_{s\in S_i}C_s(w_i)+C_{\rm project}.
\end{equation}
On GPU, we batch compatible lines in Equation~\eqref{eq:work}. Summing isolated latencies would overestimate elapsed time. Long lines increase the number of frames entering self-attention. At a fixed page resolution, an increase in the number of detected lines also increases the amount of work spent on cropping, routing and decoding.
\subsection{Page Geometry and Line Detection}
\Para{Orientation and deskew.}
A four-class network receives a grayscale $512\times512$ preview and predicts a quarter turn. In automatic mode, a nonzero candidate with probability at least 0.48 triggers an optical comparison against the input orientation. The reader scores up to three long lines from a 512-pixel detection pass. The rotation must improve the score by more than 0.035. For a weak upright prediction below 0.55, an alternative with probability at least 0.25 must improve the score by more than 0.06. Continuous deskew applies when the estimated magnitude reaches $1.5^\circ$. The reader retains the inverse transformations.
\fig{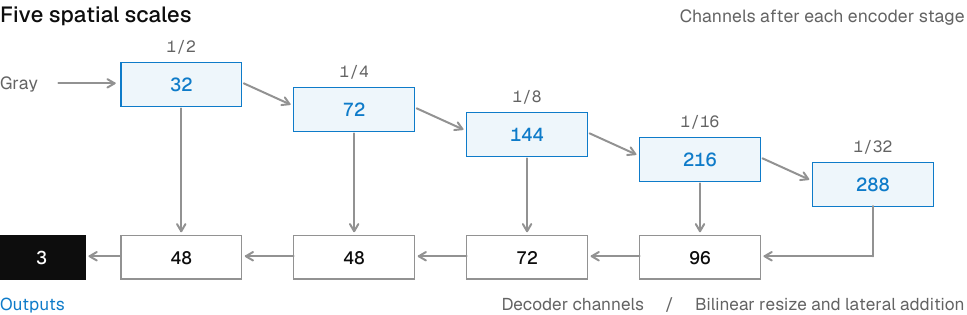}{Line detector. The encoder reduces spatial resolution by a factor of 32. Four top-down merges recover a half-resolution grid. Each merge combines a projected lateral feature with a bilinearly resized deeper feature. The last projection emits three channels.}
\Para{Quadrilateral estimation.}
The detector uses depthwise separable convolutions and elongated horizontal kernels in a feature pyramid \citep{fpn}. The exported graph contains 51 convolution operators. For logits $(z_c,z_t,z_b)$ at grid location $(x,y)$, the export returns
\begin{equation}\label{eq:maps}
 p=\sigma(z_c),\qquad d_t=\log(1+\exp z_t),\qquad d_b=\log(1+\exp z_b).
\end{equation}
Eight-connected components of $p\geq0.42$ define candidate cores. The mean probability over a component must reach 0.48. For a sufficiently long component we estimate its baseline slope $m$ from the covariance of the active coordinates and limit it to $[-0.35,0.35]$. The upper and lower intercepts are robust order statistics,
\begin{equation}\label{eq:intercepts}
 b_t=Q_{.35}(y-d_t-mx), \qquad b_b=Q_{.65}(y+d_b-mx).
\end{equation}
Evaluating these two edges at the padded horizontal limits yields a quadrilateral. A tall, narrow component follows a separate vertical rule. The reader maps the result to page pixels and samples the rectified strip from the native image.
\Para{Adaptive resolution.}
The initial long-side limit is 1,024 pixels, or 1,280 for pages at least 2,200 pixels long. Sparse or small-type pages can trigger another scale. Very large pages can use 1,280-pixel tiles at a 1,056-pixel stride. Thus a single reading pipeline can execute the detector more than once.

\subsection{Routing, Recognition and Word Alignment}
For each valid crop the router receives a normalized $32\times256$ strip. Let $p_{is}$ denote the resulting distribution over four specialists. When the page contains at least four lines, $f_s$ denotes the fraction with $p_{is}\geq0.45$. For fewer lines we use $f_s=0$. The rules apply in order.

\begin{eTable}{Route selection. The first matching rule applies. The leading class has the highest probability. Subscripts multi and hw denote multilingual and handwriting, respectively.}
\begin{tabular*}{\linewidth}{@{\extracolsep{\fill}}ll@{}}\toprule
Condition & Selected recognition path\\\midrule
CJK or multilingual leads at $p\geq0.40$ & Leading specialist\\
$f_{\rm CJK}\geq0.28$ and $p_{\rm CJK}\geq0.14$ & CJK\\
$f_{\rm multi}\geq0.28$ and $p_{\rm multi}\geq0.18$ & Multilingual\\
Handwriting leads at $p\geq0.60$, or $p\geq0.38$ with $f_{\rm hw}\geq0.55$ & Handwriting\\
Latin leads at $p\geq0.72$ & Latin\\
$f_{\rm hw}\geq0.60$ and $p_{\rm hw}\geq0.30$ & Handwriting\\
Otherwise & Leading path and possible fallback\\\bottomrule
\end{tabular*}
\end{eTable}

The fallback adds Latin to a non-Latin prediction. If Latin leads, handwriting is added when its probability reaches 0.25. We select the nonempty sequence with the highest mean decoded character score.
\Para{Line encoder.}
The recognizer preserves aspect ratio at a height of 48 pixels, with width limited to 1,408 pixels or 2,048 for a CJK candidate. Strided convolution reduces the width by a factor of four. A vertical collapse and horizontal kernels of lengths 5, 7 and 9 yield a sequence of width-384 features. Two pre-normalized attention blocks use six heads and a width-768 ReLU feed-forward sublayer \citep{attention}. A linear projection and greedy CTC decoder produce character events \citep{ctc}. The decoder masks frames beyond $\lceil w/4\rceil$ for input width~$w$.
\fig{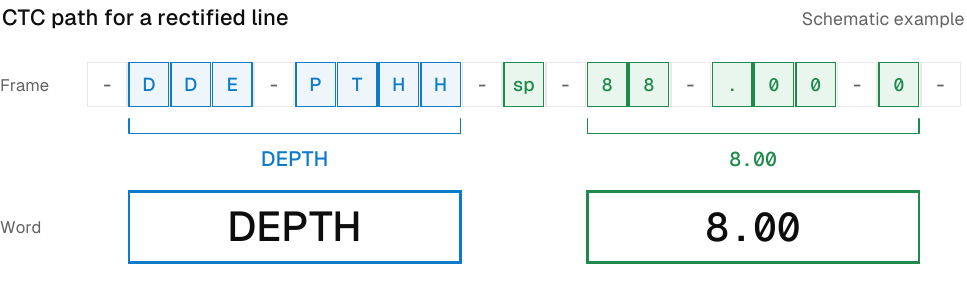}{From frames to words. Repeated labels collapse. A blank (dash) separates successive zeros. A space (sp) splits the events into word groups. The diagram illustrates the decoding rule on a constructed sequence.}
Spaces and the last glyph width bound each word in the line crop. We extend the span through nearby ink and split overlaps at a low-ink column. Vertical refinement retains at least 78\% of the initial height for print and 38\% for handwriting. We map the corners back through the inverse page transforms.

\section{Training and Component Selection}
We train the detector and recognizers separately. We compare four routing and recognition variants on the same 290 development units with SDK 1.0.0 held fixed.
\subsection{Training Objectives}
The detector learns line cores and boundary distances on real and rendered pages. The orientation network learns four quarter-turn classes. The Latin recognizer uses a 558-class output head. We refine it for 5,000 AdamW steps with batches of 192 lines. A 250-step linear warm-up reaches $9\times10^{-5}$, followed by cosine decay to $8\times10^{-6}$. We use bfloat16 for the forward pass and 32-bit floating point for the CTC loss.
\par
We distill a handwriting recognizer with three attention blocks into a student with two blocks. For a valid frame $t$, write $p_t^T$ and $q_t^T$ for teacher and student softmax distributions at temperature $T$. If $M$ is the set of unpadded frames, the training loss is
\begin{equation}\label{eq:distill}
 \mathcal L=0.65\,\mathcal L_{\rm CTC}
   +0.35\,\frac{T^2}{|M|}\sum_{t\in M}D_{\rm KL}\!\left(p_t^T\| q_t^T\right),\qquad T=2 .
\end{equation}
We train the student for 10,000 steps. Only the student runs at inference. The CJK and multilingual networks start from random weights. We train for 32,000 and 28,000 steps respectively with batches of 160 rendered lines. We train the four-way router for 9,000 steps on real and synthetic crops.

For component selection, we cross two routers with two CJK recognizers (Table~\ref{tab:components}). Holding the remaining components fixed lets us compare the two recognizers under either router. Changing the router can send a different set of lines to each recognizer.
\begin{eTable}{Router and CJK recognizer variants on development. Blue marks the selected pair. The detector, orientation model, three other recognizers and word alignment stay fixed across rows.}\label{tab:components}
\begin{tabular*}{\linewidth}{@{\extracolsep{\fill}}llrrrr@{}}\toprule
& & \multicolumn{2}{c}{Word recall (\%)} & \multicolumn{2}{c}{Task mean}\\
\cmidrule(lr){3-4}\cmidrule(l){5-6}
Router & CJK model & CORD v2 & GNHK & Public six & All seven\\\midrule
\inputrows data/selection.tex \bottomrule
\end{tabular*}
\end{eTable}

\FloatBarrier
With the release router, switching from the alternate to the selected CJK recognizer raises the seven-task mean from 74.820 to 75.655. The alternate router paired with the selected recognizer scores 75.811, but reduces recall on receipts and handwriting. We chose the configuration that preserves recall on both tasks. Only this configuration was evaluated on the held-out partition.

For Latin refinement we reserve 260 CORD crops and 300 DocLayNet lines \citep{doclaynet}. We compare the initial recognizer with moving averages at steps 2,500 and 5,000 by exact line accuracy. The decay is capped at 0.9985.
\Para{Confidence calibration.}
For the mean $m$ and minimum $u$ of the decoded character scores in a word, the SDK estimates
\begin{equation}\label{eq:score}
  \Pr(\text{correct})=\sigma\bigl(0.242818\,\mathrm{logit}(m)+0.671626\,\mathrm{logit}(u)-1.049872\bigr).
\end{equation}
The minimum makes the estimate sensitive to a single uncertain character. We fit the logistic model on 11,354 words from DocLayNet, CORD and GNHK. On these same words, expected calibration error across 15 equal-width bins falls from 0.1214 to 0.0182. This estimates fit only. Thresholds for new document types require separate validation.
\input{training}
\input{synthesis}
\input{evaluation}
\input{layout}
\input{systems}
\input{discussion}
\input{references}

\input{supplement}
\end{document}

%% file: identity.tex
\newcommand{\labname}{Pulse AI}
\newcommand{\paperauthors}{Ritvik Pandey, Mohammed Wazir Adain, Morgan Fung}
\newcommand{\paperemails}{%
  \texttt{\{\href{mailto:ritvik@runpulse.com}{ritvik},
  \href{mailto:morgan@runpulse.com}{morgan},
  \href{mailto:adain@runpulse.com}{adain}\}@runpulse.com}}
\newcommand{\modelname}{Caspian OCR Mini}
\newcommand{\modelversion}{1.0.0}
\newcommand{\sdkversion}{1.0.3}
\newcommand{\Model}{\modelname}
\newcommand{\sdkurl}{https://github.com/Pulse-Software-Corp/caspian-ocr-mini}
\newcommand{\huburl}{https://huggingface.co/pulse-ai/Caspian-OCR-Mini}
\newcommand{\papersubtitle}{High-Accuracy Document OCR on CPUs}

%% file: training.tex
\subsection{Training Sources and Language Sampling}
Latin refinement mixes document crops, negative examples and rendered text. Figure~\ref{fig:languages} shows how we allocate draws. For multilingual text, we sample a language group and then a string from its pool.
\fig{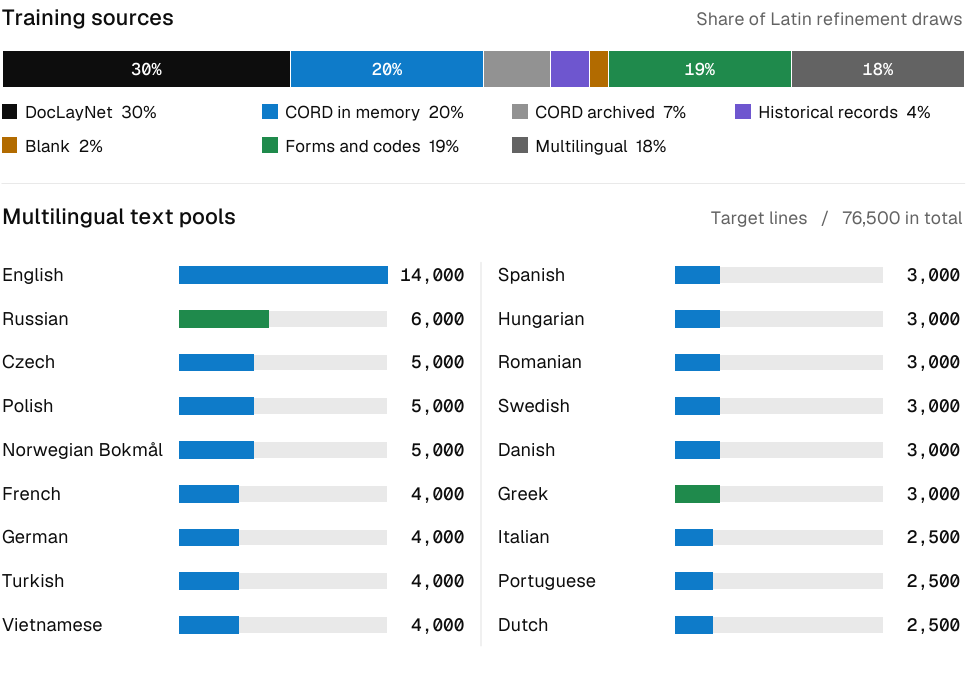}{Configured distribution for the Latin recognizer. The source mixture assumes all inputs are available. Bars show requested lines in 18 languages from the \techlink{https://data.hplt-project.org/two/}{High Performance Language Technologies (HPLT)} corpus. Blue denotes Latin script and green denotes Cyrillic or Greek. The targets describe this refinement stage only.}

Within the 18\% multilingual branch, Central European languages receive 22\% of draws. Nordic and Western European groups each receive 16\%. Turkish, Vietnamese, Russian and English each receive 10\%. Greek receives 6\%. Russian therefore accounts for $0.18\times0.10=1.8\%$ of draws when all pools are available. English also supplies text for generated forms.
\Para{Script coverage.}
We build the CJK and multilingual vocabularies from HPLT text and train on rendered lines. The heads predict 6,500 and 1,542 classes. Neither the vocabulary size nor the Latin sampler measures accuracy by language.
\Para{Input overlap.}
Across nine archives we checked 62,746 crop records (61,944 unique, including blank negatives) and 300 detection pages against 1,561 evaluation inputs (1,557 unique). No SHA-256 digest matched. This test covers exact file reuse in the audited archives. Re-encoding, cropping, shared templates and shared writers can escape detection.

%% file: synthesis.tex
\FloatBarrier
\subsection{Synthetic Line Generation}\label{sec:synthesis}
A one-pixel mark can turn an integer into a decimal. To vary the visibility of that mark while preserving the target, we render the string before applying scan artifacts (Figure~\ref{fig:synthesis}). We use separate renderers for short form fields and multilingual text.
\fig{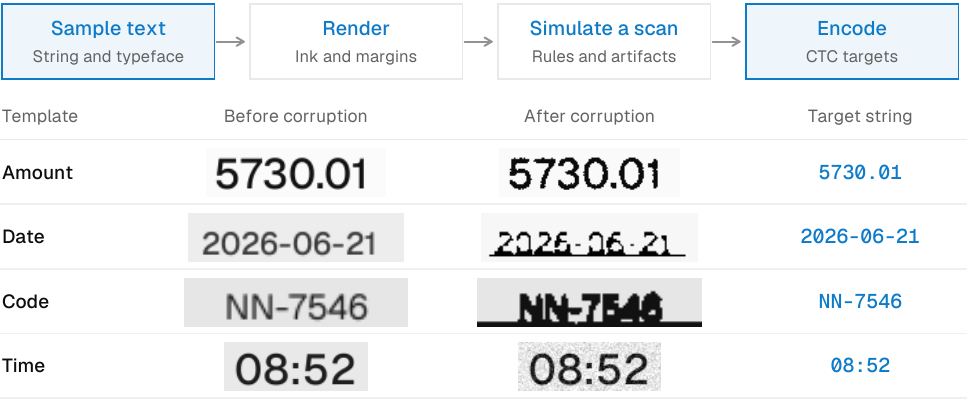}{The form renderer captures each field before adding rules and after simulating a scan. For each field type we show the first eligible pair read correctly under both conditions in Section~\ref{sec:stress}.}
\Para{Text and structure.}
Synthetic lines account for 37\% of the Latin refinement mixture when all sources are available. Over $5{,}000\times192$ draws, we expect 182,400 form lines and 172,800 multilingual lines. A string may appear in several fonts or under different transforms.

The form renderer draws amounts, labels and identifiers (40\%), a second set of templates (30\%) and English excerpts (30\%). Identifiers include confusable pairs such as 0/O and 1/I. We uppercase excerpts with probability 0.45. For multilingual text we choose a text pool, compatible fonts and a length limit of 8--66 characters.
\Para{Scan artifacts.}
The renderer samples font size (15--34 pixels), background (218--255) and ink intensity (0--80). With probability 0.48 it places a solid or dashed rule within two pixels of the lower text edge. Top and side rules have separate controls. We can combine stroke changes (45\%), Gaussian noise (55\%), thresholding at 135--205 (55\%) and downsampling to 45--85\% of the original dimensions (45\% for heights of at least 16 pixels).
\Para{Preparing the CTC target.}
We perturb real and rendered crops alike, with at most one additional appearance transform. We resize to height 48 and clip width $w$ to $[16,1280]$. After Unicode normalization to form C (NFC) we retain in-vocabulary characters and cap the target at $\max(1,\lfloor w/4\rfloor-2)$ characters. CTC uses $\lceil w/4\rceil$ unpadded frames.

%% file: evaluation.tex
\FloatBarrier
\section{Evaluation Protocol}\label{sec:protocol}
We group 1,561 images into 1,559 units (Table~\ref{tab:protocol}), using 290 for model selection and reserving 1,269 for comparison. Before reusing baseline results we checked the image hashes, ordering and scoring denominators against the evaluation inputs.
\begin{eTable}{Evaluation units by task. We count pages except for ParseBench, where 508 pages form 506 documents. Only the business documents are private.}\label{tab:protocol}
\begin{tabular*}{\linewidth}{@{\extracolsep{\fill}}llrrr@{}}\toprule
Benchmark & Metric & Development & Reserved & Full\\\midrule
Business documents & Localized word recall & 91 & 315 & 406\\
CORD v2 \citep{cord} & Localized word recall & 18 & 82 & 100\\
GNHK \citep{gnhk} & Localized word recall & 29 & 143 & 172\\
FUNSD \citep{funsd} & Localized word recall & 9 & 41 & 50\\\addlinespace[3pt]
ParseBench \citep{parse} & Required-token coverage & 91 & 415 & 506\\
Invoices \citep{inv} & Token recall & 15 & 110 & 125\\
OmniDocBench \citep{omni} & Normalized edit similarity & 37 & 163 & 200\\\midrule
\textbf{All tasks} & & \textbf{290} & \textbf{1,269} & \textbf{1,559}\\\bottomrule
\end{tabular*}
\end{eTable}
CORD v2 denotes the Consolidated Receipt Dataset, GNHK the GoodNotes Handwriting Kollection and FUNSD the Form Understanding in Noisy Scanned Documents dataset. Our inputs and metrics can differ from those of the original leaderboards.
\Needspace{5\baselineskip}
\subsection{Localized Word Recall}
A word must have both the correct text and a matching polygon. We normalize strings to NFC, fold whitespace and preserve case. For a prediction $P$ and reference $G$ with equal strings, define intersection over union (IoU) $u=|P\cap G|/|P\cup G|$ and containment $m=|P\cap G|/\min(|P|,|G|)$. A pair is eligible if
\begin{equation}\label{eq:eligible}
 u\geq0.30\qquad\text{or}\qquad (u\geq0.20\ \text{and}\ m\geq0.70).
\end{equation}
The second condition in Equation~\eqref{eq:eligible} admits a tight word box inside a wider reference. We solve a one-to-one assignment within connected components. On GNHK, we first discard predictions centered in designated ignore regions. Recall is the total number of matched words divided by the total number of reference words within the task.
\subsection{Document Content}
For ParseBench, we apply Unicode compatibility normalization (NFKC), lowercase the text and split it into alphanumeric runs. We average the fraction of required tokens found per document. For invoices, we count tokens with multiplicity, treating Chinese, Japanese and Korean characters individually, and pool recall across pages. For OmniDocBench, we lowercase and collapse whitespace, then average $1-d(r,h)/\max(1,|r|,|h|)$ across pages. Here $d$ is the Levenshtein distance between reference $r$ and hypothesis $h$. This score penalizes changes in reading order.

Each task contributes equally to the mean on a scale from 0 to 100. For example, the 315 reserved business pages and the 41 reserved FUNSD pages each account for one seventh of the final score. We compute the public mean over the six tasks with public inputs. We calculate differences before rounding the scores displayed in the tables. Appendix~\ref{sec:supplement} gives the full results and resampling procedure.

\newcommand{\scoretable}[1]{%
\fontsize{9.15}{11.35}\selectfont\setlength{\tabcolsep}{1.55pt}%
\renewcommand{\arraystretch}{1.15}%
\begin{tabular*}{\linewidth}{@{\extracolsep{\fill}}lrrrrrrr@{}}\toprule\addlinespace[1.5pt]
\textbf{Benchmark} & \shortstack[r]{\textbf{Caspian}\\\textbf{OCR Mini}} & OCRia-nano & \shortstack[r]{Indra\\1.2} & \shortstack[r]{PP-OCRv6\\Small} & docTR & \shortstack[r]{PP-OCRv6\\Tiny} & \shortstack[r]{Tesseract\\5}\\\midrule
\inputrows data/#1.tex \bottomrule\end{tabular*}}

\section{Recognition Accuracy}\label{sec:results}
Table~\ref{tab:reserved} reports results for the held-out units. \Model{} ranks first on the seven-task mean (73.88) and the public mean (72.05). On receipts, it recovers 90.17\% of reference words with the correct text and location.
\begin{eTable}{Reserved accuracy on 1,269 units. The first four rows give localized word recall. The next three use the content metrics in Table~\ref{tab:protocol}. The public mean covers 954 units. Each row highlights the highest score in blue. All systems ran on CPU except docTR, which ran on an H100.}\label{tab:reserved}
\scoretable{reserved}
\end{eTable}
\fig{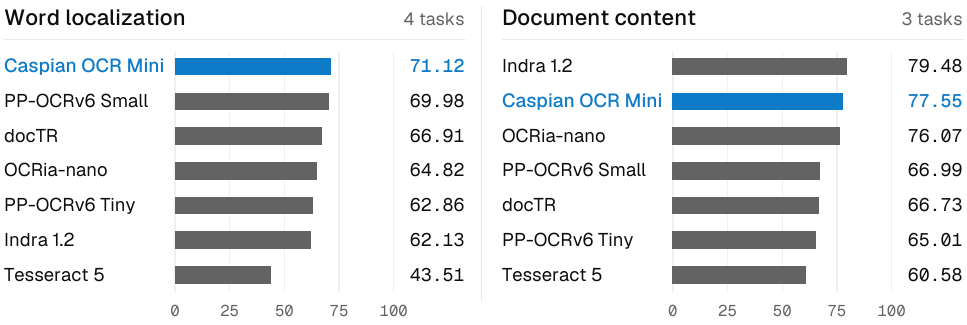}{Accuracy by task family on the reserved partition. Each panel ranks the seven readers by their mean score within that family. The four word tasks contribute $4/7$ of the overall score and the three content tasks contribute $3/7$. Blue marks Caspian OCR Mini.}

Figure~\ref{fig:families} separates word localization from document content. \Model{} averages 71.12 on the four word tasks and 77.55 on the three content tasks. The 1.14-point margin on word tasks has a paired 95\% interval of $-0.49$ to $+2.85$. The interval includes zero. \Model{} recovers the most words on business documents, receipts and handwriting. PP-OCRv6 Small recovers the most on FUNSD.

The seven-task margin is 4.23 points. To account for uncertainty in the identity of the runner-up, we compare \Model{} with the highest-scoring alternative in each of 10,000 paired bootstrap samples. This gives a 95\% interval of 2.99--5.07 points. Excluding the private business documents changes the runner-up and reduces the margin to 3.76 points (95\% interval 2.33--4.89).

We also recompute the ranking after dropping each task in turn. \Model{} ranks first in all seven comparisons. The smallest margin is 0.82 points when we omit OmniDocBench (Figure~\ref{fig:sensitivity}).

\FloatBarrier
\subsection{Word Localization and Transcription}\label{sec:local}
A word can satisfy the primary matching rule with a box that is too loose for redaction or highlighting. We repeat the assignment at fixed intersection over union (IoU) thresholds. Figure~\ref{fig:localization} compares recall on receipts and handwritten pages. Table~\ref{tab:words} also gives precision and F1 for all four word tasks. These comparisons use the full panel, including the development units.
\fig{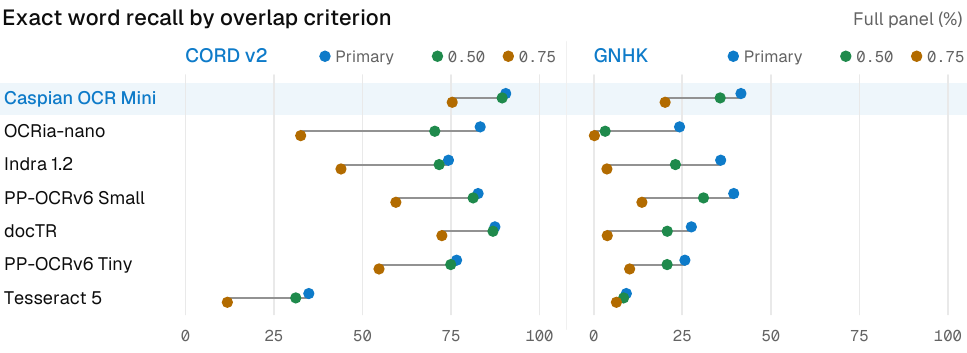}{Exact word recall on the full receipt and handwriting sets. Blue marks the primary rule, green an IoU threshold of 0.50 and amber a threshold of 0.75. The same percentage scale applies to both panels.}
\begin{eTable}{Word recognition on the full panel. Predictions exclude ignored regions. Matches require correct text and location. Precision divides matches by predictions and recall by reference words. The F1 score is their harmonic mean. The last two columns report recall at stricter IoU thresholds. All rates are percentages.}\label{tab:words}
\fontsize{8.95}{10.5}\selectfont\renewcommand{\arraystretch}{1.105}
\setlength{\tabcolsep}{2.3pt}
\begin{tabular*}{\linewidth}{@{\extracolsep{\fill}}llrrrrrrr@{}}\toprule
& & \multicolumn{2}{c}{Word counts} & \multicolumn{3}{c}{Primary rule (\%)} & \multicolumn{2}{c}{Recall (\%)}\\
\cmidrule(lr){3-4}\cmidrule(lr){5-7}\cmidrule(l){8-9}
Dataset & Reader & Predicted & Matched & Precision & Recall & F1 & IoU 0.50 & IoU 0.75\\\midrule
\inputrows data/words.tex \bottomrule
\end{tabular*}
\end{eTable}
On CORD v2, Caspian OCR Mini leads docTR by 3.06 points under the primary rule (paired 95\% interval 1.07--5.16). At IoU 0.75, it recovers 75.34\% of words and docTR recovers 72.41\%. On GNHK, Caspian OCR Mini matches 4,015 words under the primary rule (41.57\%), 197 more than PP-OCRv6 Small. The two systems predict 9,279 and 6,769 words, respectively. The gain in recall comes with lower precision (43.27\% versus 56.40\%). The \techlink{\sdkurl/blob/main/benchmarks/word_scores.csv}{complete word results} cover all seven readers.

%% file: layout.tex
\FloatBarrier
\subsection{Polygon Overlap and Localization Recall}
Word overlap and transcription can fail separately. We ran the Caspian OCR Mini CPU reader on all 728 pages with word annotations. At each threshold $\tau$, we first compute a maximum-cardinality one-to-one assignment using polygon IoU alone. We then solve the assignment again with equal text as an additional constraint. Dividing each count by the number of reference words gives spatial recall and exact recall, respectively.
\fig{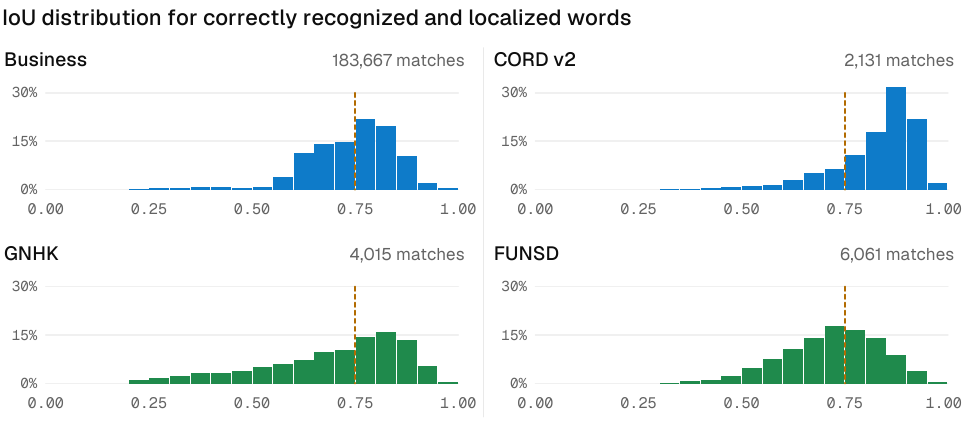}{Overlap among primary matches. Each bar spans 0.05 IoU and gives the share of primary exact matches in that interval. The dashed line marks 0.75. Each panel has its own denominator. Missed and incorrectly transcribed words are excluded from these distributions.}
\begin{eTable}{Localization with and without transcription. Spatial recall uses polygons alone. Exact recall also requires the correct text. Both use every reference word. Median IoU and the interquartile range (IQR) use the matches in Figure~\ref{fig:iou}. The last row pools individual words.}
\begin{tabular*}{\linewidth}{@{\extracolsep{\fill}}lrrrrrrr@{}}\toprule
& & \multicolumn{2}{c}{Spatial recall (\%)} & \multicolumn{2}{c}{Exact recall (\%)} & \multicolumn{2}{c}{Matched IoU}\\
\cmidrule(lr){3-4}\cmidrule(lr){5-6}\cmidrule(l){7-8}
Dataset & Words & IoU 0.50 & IoU 0.75 & IoU 0.50 & IoU 0.75 & Median & IQR\\\midrule
\inputrows data/overlap.tex \bottomrule
\end{tabular*}
\end{eTable}

At IoU 0.50, 207,011 words have a spatial match and 190,897 have an exact match. At 0.75, exact recall ranges from 20.16\% on handwriting to 75.34\% on receipts. Business documents contribute 215,271 of 235,992 words. The task mean weights each application equally.
\Para{Word alignment at fixed weights.}
On 581 reserved pages (184,676 words), SDK 1.0.1 raises exact recall at IoU 0.75 from 20.70\% to 44.75\% relative to SDK 1.0.0 (38,219 to 82,645 matches). At 0.50, recall rises from 71.11\% to 80.66\%. Median IoU among primary matches rises from 0.672 to 0.760. Each run determines its own matches.

\FloatBarrier
\Needspace{5\baselineskip}
\subsection{Reading Order Across Page Layouts}
The SDK recursively splits the word set at vertical gutters, then at horizontal whitespace when no vertical split is suitable. It groups the remaining words by line and sorts them according to script direction. Numeric density and column geometry help distinguish tables from prose. Recursion stops at fewer than six words or depth twelve.
\Para{Reference blocks.}
We matched all 200 OmniDocBench pages to their annotated layouts by normalized reference text and checked page dimensions \citep{omni}. Of 3,559 nonempty text regions in the transcription protocol, 3,137 have a unique explicit order and a usable polygon. We assign a word to a region only if its center falls inside that region alone. A region's position is the median output index of its assigned words. This gives positions for 3,107 regions (99.04\%). The diagnostic uses reference geometry and evaluates block sequence only.

For regions $i<j$ in reference order, we count a success if both positions exist and $r_i<r_j$. Ties receive zero credit. The main denominator counts pairs with both positions. Four pages lack a comparable pair.
\fig{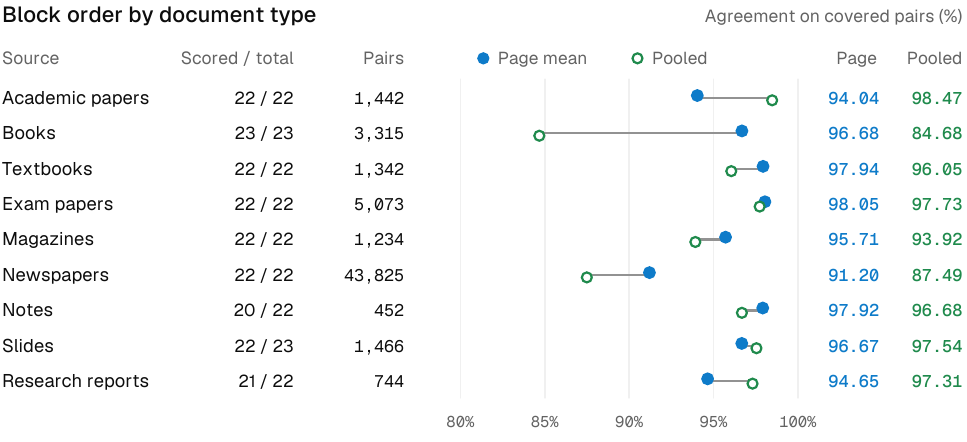}{Within-page order agreement. Counts give scorable pages out of all pages and covered pairs. Blue gives each page equal weight. Green gives each pair equal weight, so pages containing more blocks contribute more to the result.}

The page mean is 95.86\% (95\% interval 94.33--97.20 from 10,000 page resamples, seed 270). Pooled agreement is 89.26\% (52,567/58,893). Newspapers supply 43,825 covered pairs. Counting missing pairs as errors gives 87.14\% (52,567/60,323). Among adjacent blocks, 2,723 of 2,880 covered pairs are in order (94.55\%). This diagnostic is separate from the seven-task score and the official OmniDocBench protocol.

%% file: systems.tex
\FloatBarrier
\section{Inference Performance and Compute Cost}
We timed SDK 1.0.1 with local model files, one single-threaded worker per CPU core or one page at a time on GPU. SDK \sdkversion{} uses the same weights and skips invalid line transforms.
\Needspace{5\baselineskip}
\subsection{Throughput, Latency and Memory}
The mixed panel contains 16 receipts and 16 handwritten pages. The dense panel contains 40 business pages, 12 receipts and 12 handwritten pages.
\fig{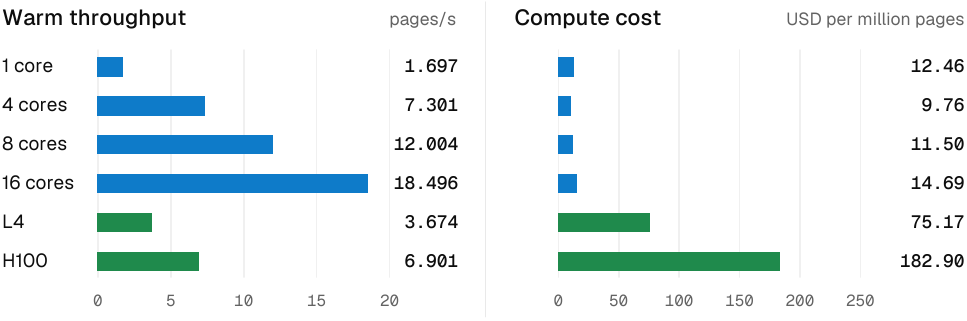}{CPU scaling and GPU performance on the mixed panel. Four cores minimize projected compute cost (\$9.76 per million pages). Sixteen CPU cores give the highest throughput for this model. The H100 gives the lowest median latency.}
\begin{eTable}{Installed SDK performance. Mixed entries give medians of three trials. Dense entries use one trial. Latencies are the median and 95th percentile. Host memory sums resident sizes in gibibytes (GiB), counting shared pages in each process and excluding GPU memory.}
\fontsize{9.35}{10.8}\selectfont\renewcommand{\arraystretch}{1.12}
\begin{tabular*}{\linewidth}{@{\extracolsep{\fill}}llrrrrrr@{}}\toprule
& & & & \multicolumn{2}{c}{Latency (ms)} & USD per & Memory\\
\cmidrule(lr){5-6}
Panel & Allocation & Workers & Pages/s & Median & 95th & million pages & (GiB)\\\midrule
\inputrows data/timing.tex \bottomrule
\end{tabular*}
\end{eTable}
Latency covers the SDK call and device synchronization. Throughput includes image decoding, dispatch and queue drain. Both exclude model transfer, startup, warm-up, PDF rendering and network transit.
\Para{Rates and assumptions.}
At $q$ pages/s and USD $r$ per hour, a million pages cost $10^6r/(3600q)$ USD. Hourly rates are USD 0.04716 per CPU core, 0.007992 per GiB, 0.7416 per L4 and 4.2912 per H100. Each GPU adds four host cores and 8 GiB. For $n$ CPU cores we use $2+1.625n$ GiB ($2+3.5n$ for docTR). Projections assume full use and exclude storage, transfers and retries.

\subsection{Runtime Configuration and Baseline Performance}
The balanced CPU profile uses a 32-bit floating-point (FP32) detector and dynamically quantized 8-bit integer (INT8) recognizers in ONNX Runtime 1.22.1. CUDA uses FP32 networks with ONNX Runtime GPU 1.19.2 \citep{ort}.
\Para{GPU batching.}
The GPU groups lines by recognizer and padded width $W=32\lceil w/32\rceil$. It processes each group in chunks of at most
\begin{equation}\label{eq:batch}
 b(W)=\min\{32,\max\{1,\lfloor16{,}384/W\rfloor\}\}.
\end{equation}
A batch holds 32 lines at 512 pixels and eight at 2,048 pixels. Width variation can leave small groups. Batches never span requests.
\begin{eTable}{Model size and warm performance on the mixed panel. File sizes exclude runtime memory. Latency is the median and 95th percentile in milliseconds. The baseline runs include image decoding in the latency timer. The companion tables also cover one, four and eight CPU cores.}
\begin{tabular*}{\linewidth}{@{\extracolsep{\fill}}llrrrrr@{}}\toprule
Reader & Device & \shortstack[r]{Files\\(MB)} & \shortstack[r]{Median\\(ms)} & \shortstack[r]{95th\\(ms)} & Pages/s & \shortstack[r]{USD per\\million pages}\\\midrule
\inputrows data/other.tex \bottomrule
\end{tabular*}
\end{eTable}
\Para{Baseline interfaces.}
We use LiteParse with OCRia-nano \citep{ocria}, Indra 1.2 \citep{indra}, the PP-OCRv6 Small and Tiny exports \citep{pp,paddle}, docTR with DB-ResNet50 and PARSeq \citep{doctr,parseq}, and Tesseract 5 with English data \citep{tess}. Caspian OCR Mini and Indra return transcripts. The PP-OCRv6 adapter orders words by position. The remaining adapters preserve emission order.

On the mixed panel, 16 CPU workers process 18.50 pages/s. A single H100 worker returns a page in 90\,ms at the median, compared with 541\,ms on the 16-worker CPU run. We timed OCRia-nano, Indra and Tesseract on CPU only.
\Para{Cost of word alignment.}
We alternated SDKs 1.0.0 and 1.0.1 on the same workers and mixed inputs. The revised alignment added 22.1\,ms per page on one core. Median paired throughput fell 3.8\% on one core (eight pairs), 4.1\% on 16 cores and 12.5\% on H100 (four pairs each).
\Para{Cross-device accuracy.}
On an L4 we recovered 2,129 of 2,356 CORD words (90.37\%) and 4,008 of 9,658 GNHK words (41.50\%). Quantization, padding and numerical precision can change the decoded sequence. The seven-task tables apply to the balanced CPU profile. These checks do not establish parity on every task.

\Needspace{10\baselineskip}
\section{Model Files, Reproducibility and License}\label{sec:release}
Model \modelversion{} ships with Python SDK \sdkversion. The release contains 12 Open Neural Network Exchange (ONNX) graphs using opset 17, four vocabulary files and one calibration file. The complete collection occupies 116.91 MB. An application needs only one variant of each applicable graph. Loading every specialist increases the balanced file footprint from 12.39 to 40.73 MB and the floating-point footprint from 20.11 to 79.19 MB.
\begin{eTable}{Graph inventory. Sizes in decimal MB, excluding vocabularies and calibration. The element count includes all scalar values in FP32 graph initializers, including constants. Each shared module has only one FP32 file. Balanced uses FP32 detection and INT8 recognition.}
\begin{tabular*}{\linewidth}{@{\extracolsep{\fill}}lrrrrl@{}}\toprule
Module & Convolutions & Elements & INT8 (MB) & FP32 (MB) & Output\\\midrule
Orientation & 21 & 224,164 & \multicolumn{2}{c}{0.90 (shared FP32)} & 4 angles\\
Line detector & 51 & 663,779 & 0.86 & 2.67 & 3 maps\\
Router & 13 & 58,948 & \multicolumn{2}{c}{0.24 (shared FP32)} & 4 paths\\
Latin & 28 & 4,070,478 & 8.58 & 16.29 & 558 classes\\
Handwriting & 28 & 3,940,348 & 8.44 & 15.77 & 220 classes\\
CJK & 28 & 6,358,148 & 10.88 & 25.44 & 6,500 classes\\
Multilingual & 28 & 4,449,318 & 8.96 & 17.81 & 1,542 classes\\\bottomrule
\end{tabular*}
\end{eTable}
\Needspace{10\baselineskip}
\subsection{Reproducibility}
The \techlink{\sdkurl/blob/main/PROVENANCE_MANIFEST.json}{provenance manifest} identifies the 17 files and their SHA-256 hashes. The benchmark directory contains per-task aggregates, timing trials, paired summaries, scoring code and a validation script. Running \texttt{python benchmarks/validate.py} checks internal consistency. Repeating the comparison requires the corresponding inputs and per-unit predictions. We do not distribute the business documents, training corpora or per-page benchmark outputs.
\par
The operating profile depends on page density, language mix and the number of fallback routes. A cropped scan with few lines may give the router little evidence. A rare script on a page dominated by another script can enter the wrong branch. Errors in segmentation also propagate to word alignment. Optical confidence alone cannot certify a value.
\subsection{License and Access}
The \techlink{\sdkurl/blob/main/LICENSE-CODE}{SDK and CLI} use Apache License 2.0. The \techlink{\huburl/blob/main/LICENSE}{Pulse Open-Weights Model License v1.2} covers model files. Anyone, including competitors, may evaluate and publish results under Section~2(d) without prior approval. Report the version and material changes.
\par
Competitors need a separate written license for other uses. For commercial or internal business use under Section~2(b), group revenue over the last 12 months and total outside funding must each be below USD 1 million. Sections 3 and 4 govern competitive use, distillation and redistribution. Contact \href{mailto:security@runpulse.com}{security@runpulse.com}.

%% file: discussion.tex
\Needspace{10\baselineskip}
\section{Error Analysis}\label{sec:stress}
\subsection{Robustness to Simulated Scan Artifacts}
We run the balanced CPU reader on 64 pairs of sheets with two rows per field type. Each pair shares the same text, font, position, ink and background. We apply the scan effects from Section~\ref{sec:synthesis} to the second sheet, omitting the later crop perturbation.
\begin{eTable}{Exact field recovery on 512 paired inputs. The four counts are mutually exclusive. Each field type contributes 128 pairs. The last two columns report exact recovery before and after simulated damage.}
\begin{tabular*}{\linewidth}{@{\extracolsep{\fill}}lrrrrrr@{}}\toprule
 & \multicolumn{4}{c}{Exact readings (pairs)} & \multicolumn{2}{c}{Recovery (\%)}\\
\cmidrule(lr){2-5}\cmidrule(l){6-7}
Field & Both & Clean only & Damaged only & Neither & Clean & Damaged\\\midrule
\inputrows data/fields.tex \bottomrule
\end{tabular*}
\end{eTable}
We assign words to 80-pixel rows by their centers, concatenate them from left to right and remove whitespace. All remaining characters must match exactly. Empty rows count as errors. We use two weights of the Geist typeface and seed 27. The source includes the renderer and scorer.
\fig{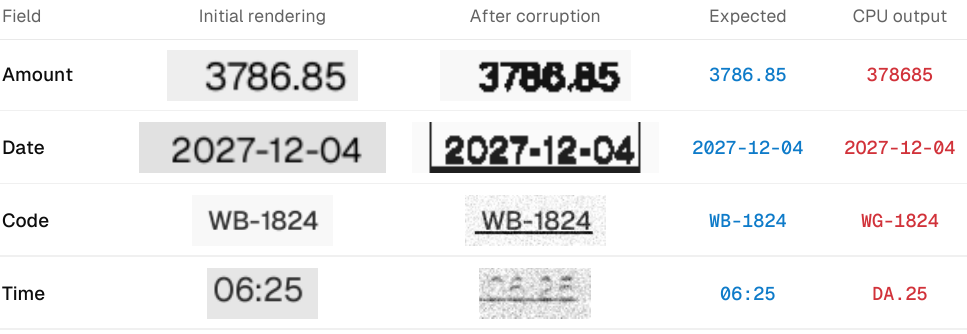}{Observed transcription errors. For each field type we show the first pair with an exact initial reading and a nonempty, incorrect second reading. We display crops up to 224 pixels wide. The table includes all fields.}

Exact recovery falls from 501 to 414 fields, a loss of 16.99 points (95\% interval 14.06--20.12 from 10,000 paired sheet resamples). Two damaged rows have no output. A further 96 contain incorrect text. Times lose 32 net matches, compared with 13 for dates.
\par
This experiment uses new strings and a training renderer. The results depend on the layout and the combination of transformations. Real scans may produce different errors, and the experiment does not isolate how each transformation affects training. We exclude the sheets from the ranking.

\Needspace{5\baselineskip}
\subsection{Failure Modes and Future Work}\label{sec:failure}
Figure~\ref{fig:documents} illustrates two limits of word recall as a measure of document quality.
\fig{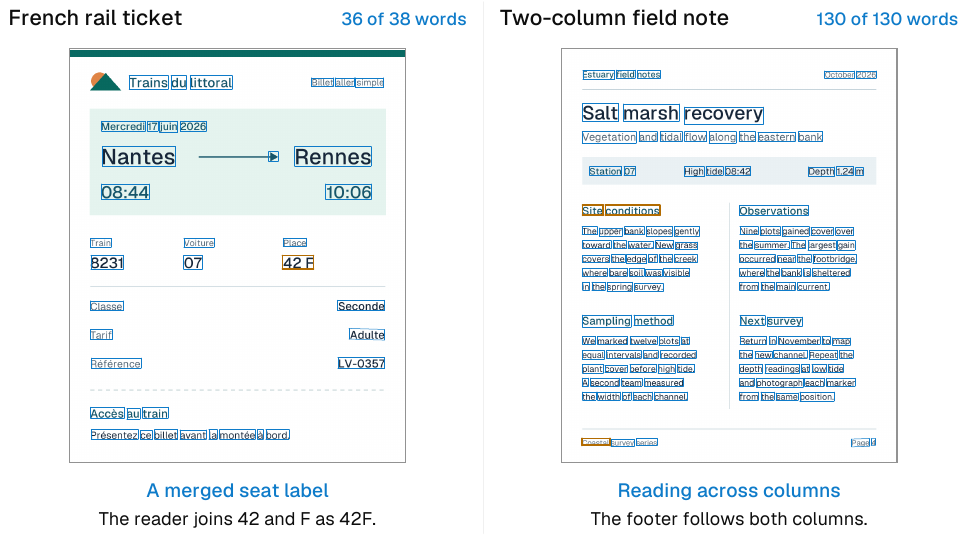}{CPU word polygons on two pages created for illustration. Amber marks the seat, the heading \emph{Site conditions} and the start of the footer. Counts require exact text and a spatial match under the primary rule.}
\Para{Short fields.}
On the ticket, the reader correctly returns carriage \texttt{07}, but joins the separate seat tokens \texttt{42} and \texttt{F} into a single word. In Figure~\ref{fig:errors}, simulated damage changes a zero to the letter O in a date and a B to a G in a code. Training on identifiers that differ by a single character could reduce these errors. A useful control is the rate of new errors on previously correct identifiers.
\Para{Word boundaries.}
On GNHK, 4,015 words match under the primary rule and 1,947 at IoU 0.75. To isolate errors on slanted or overlapping words, one could hold the decoded text fixed and compare the predicted edges with the contours of the strokes.
\Para{Multi-column order.}
The reader places the field note title before both columns and the footer after them. Reversing the columns would leave all 130 words correct. In the order diagnostic, 6,326 covered pairs are reversed or tied. Detecting regions that span columns before splitting the page could reduce these errors.

\Para{Table structure.}
A parser can read every word correctly and still assign a value to the wrong column. PulseBench-Tab~\citep{pulsebenchtab} scores cell text and adjacency jointly.

\Needspace{7\baselineskip}
\section{Conclusion}
With 40.73\,MB of CPU model files, \Model{} achieves the highest seven-task mean among the seven systems we tested. Refining word boundaries at fixed weights more than doubles exact recall at IoU 0.75 on held-out pages and reduces throughput by 4.1\% on 16 CPU cores. At this threshold, the reader recovers three quarters of the words on receipts and only one fifth on handwritten pages.

%% file: references.tex
\clearpage
\phantomsection
\addcontentsline{toc}{section}{References}
\setlength{\bibsep}{8pt}

%% file: supplement.tex
\appendix
\clearpage\section{Supplementary Evaluation Results}\label{sec:supplement}
\begin{eTable}{Full results including 290 development units. The seven tasks cover 1,559 units. The public six cover 1,153. Blue marks each row maximum. Table~\ref{tab:reserved} reports the reserved results.}\label{tab:complete}
\scoretable{full}
\end{eTable}
\Para{Partition assignment.}
A fixed hash of each image digest or ParseBench document identifier assigns 290 units to development. The \techlink{\sdkurl/blob/main/benchmarks/development_indices.json}{split file} gives their positions within each task. We reserve the remaining 1,269 units. Authors and templates may recur across partitions or in training.
\Para{Paired bootstrap.}
We draw units with replacement within tasks, using identical draws for all readers. Each of 10,000 draws (seed 261214) recomputes the pooled rates and task means. The intervals are the 2.5th and 97.5th percentiles of the paired score differences.
\begin{eTable}{Margins in points. The fixed interval uses the named reader in every draw. The reselected interval uses the strongest competitor on each draw.}\label{tab:margins}
\begin{tabular*}{\linewidth}{@{\extracolsep{\fill}}llrrr@{}}\toprule
Panel & Runner-up & Lead & Fixed, 95\% & Reselected, 95\%\\\midrule
\inputrows data/intervals.tex \bottomrule
\end{tabular*}
\end{eTable}
\fig{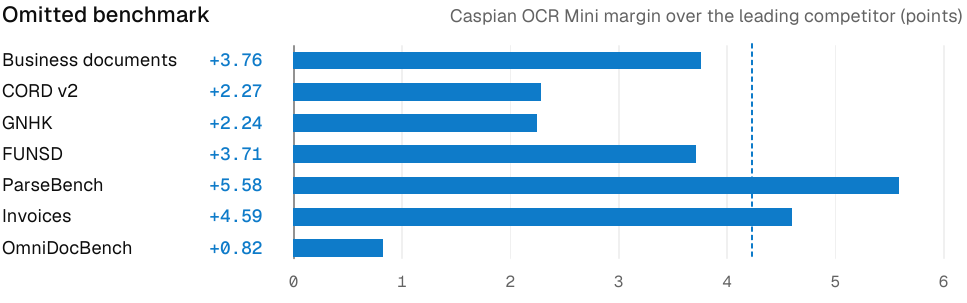}{Sensitivity to task composition. Each row omits one benchmark and compares Caspian OCR Mini with the best competitor on the remaining six. The dashed line marks the original 4.23-point lead.}